\documentclass[11pt]{article}
\usepackage{vajp}
\hypersetup{pdftitle={Masked Video-Action Prediction},pdfauthor={Zihan Jin, Dongze Ye, Shawn Li, Yuehan Qin, Defu Cao, Yue Zhao}}
\usepackage{array}
\usepackage{colortbl}
\usepackage{tabularx}
\newcolumntype{L}{>{\raggedright\arraybackslash}X}
\newcolumntype{C}{>{\centering\arraybackslash}X}
\newcommand{\lightrule}{\arrayrulecolor{black!18}\specialrule{0.4pt}{0.5pt}{0.5pt}\arrayrulecolor{black}}

\newcommand{\ours}{\textsc{VAJP}}
\newcommand{\lewm}{\texttt{LeWM}}
\newcommand{\dinowm}{\texttt{DINO-WM}}
\newcommand{\orthsig}{\texttt{Orth-SIGReg}}
\newcommand{\iidsig}{\texttt{i.i.d.\ SIGReg}}
\newcommand{\env}[1]{\texttt{#1}}
\newcommand{\pshade}{\cellcolor{zpaneldeep!70}}
\DeclareRobustCommand{\pswatch}[1]{{\setlength{\fboxsep}{1.2pt}\colorbox{zpaneldeep!70}{\strut #1}}}
\title{Masked Video--Action Prediction}
\shorttitle{Masked Video--Action Prediction}
\authors{Zihan Jin, Dongze Ye, Shawn Li, Yuehan Qin, Defu Cao, Yue Zhao}
\affiliations{University of Southern California}
\date{December 2026}
\venue{}
\codeurl{\url{https://github.com/Zihan-Zoe/VA-Joint-Predictor}}
\dataurl{\url{https://huggingface.co/datasets/Zihan-Zoe/VA-Joint-Predictor}}

\begin{document}
\maketitle

\begin{abstract}
\textbf{Actions are not merely conditions of a world model; they are part of the world being modeled.}
Today's latent world models learn a single mapping: given the current frame and an action, predict the next frame, $\hat{z}_{t+1} = F_\theta(z_t, a_t)$.
Inferring the action behind a transition then needs a separate inverse dynamics model, and planning needs a policy head or thousands of sampled rollouts.
We introduce the Video--Action Joint Predictor (\textbf{\ours{}}), which writes a trajectory as one interleaved sequence of frames and actions and trains a single bidirectional Transformer to fill in whatever is masked.
Masking the future gives forward prediction, masking the actions gives action inference, and keeping only the start and the goal gives planning: one model, different masks.
Planning thus becomes \emph{masked inference rather than search}.
Naive joint training, however, collapses into \emph{action blindness}: the model predicts frames accurately while its predictions become insensitive to the actions. We identify two causes of this collapse and eliminate both with block-span masking and visual-only regularization.
The resulting $1.15$\,M model plans in a single $1.8$\,ms forward pass without CEM, and this search-free plan already beats the CEM planners of matched and larger baselines on 3D \env{Cube} ($76\text{--}78\%$ vs.\ at most $66\%$) and on a Navier--Stokes fluid task ($98\%$ vs.\ $74\%$); when more accuracy is needed, the same plan warm-starts CEM.
Overall, \ours{} beats a matched forward-only predictor on three of four core domains and outperforms the $17\times$ larger \dinowm{} by $11\%$ on average.
It reaches $94\%$ under a moving camera and $100\%$ under brightness and noise shifts, and, trained from raw pixels with the same \texttt{ViT-Tiny} encoder as \lewm{} at less than half its size, beats \lewm{} on both tested domains.
\end{abstract}

\section{Introduction}
\label{sec:intro}

\paragraph{The Problem: Actions Are Only Inputs.}
Predicting in a learned latent space is a leading approach to decoder-free visual world models~\citep{assran2023ijepa,zhou2024dinowm,assran2025vjepa2,maes2026lewm}.
They all learn the same single mapping: given the current frame and an action, predict the next frame,
\begin{equation}
    \hat{z}_{t+1} = F_\theta(z_t, a_t).
    \label{eq:classical_wm}
\end{equation}
Frames are the only prediction target; actions are only inputs.
Everything else a controller needs must be added on top: inferring which action caused a transition requires a separate inverse dynamics model, and reaching a goal requires a policy head or a search such as CEM with thousands of rollouts per step.

\begin{figure}[t]
\centering
\includegraphics[width=\textwidth]{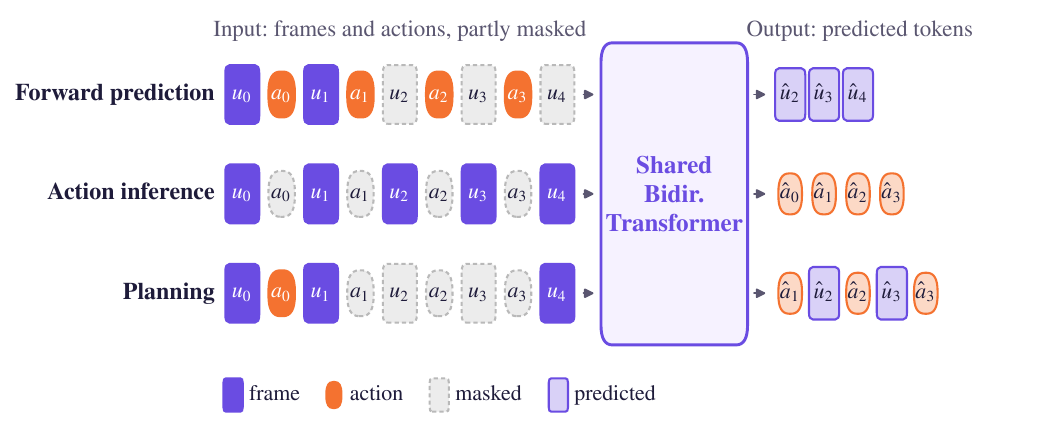}
\caption{\textbf{\ours{}: one model, different masks.} A trajectory is written as one interleaved sequence of frame tokens $u_t$ and action tokens $a_t$, and a single bidirectional Transformer predicts whatever is masked. Masking the future gives forward prediction, masking the actions gives action inference, and keeping only the start and the goal gives a plan in one forward pass. The weights are shared; only the mask changes.}
\label{fig:design}
\end{figure}

\paragraph{Our Approach: Model Frames and Actions Together.}
We write a trajectory as one interleaved sequence of frames and actions,
\begin{equation}
    X = [u_0, b_0, u_1, b_1, \dots, b_{T-2}, u_{T-1}],
    \label{eq:unified_seq}
\end{equation}
and train the Video--Action Joint Predictor (\textbf{\ours{}}), a single bidirectional Transformer with $1.15$\,M parameters, to fill in whatever part of the sequence is masked:
\begin{equation}
    \hat{Z}_{\text{masked}} = F_\theta(Z_{\text{visible}}, M).
    \label{eq:joint_vajp}
\end{equation}
Different tasks become different masks on the same model (Figure~\ref{fig:design}):
\begin{itemize}
    \item mask the future frames $\Rightarrow$ forward prediction;
    \item mask the actions $\Rightarrow$ action inference;
    \item keep only the start and the goal and mask everything in between $\Rightarrow$ planning.
\end{itemize}
One model, one checkpoint, no separate forward, inverse, or policy module.

\paragraph{The Difficulty: Action Blindness.}
Trained naively, this model looks good on open-loop prediction yet ignores the actions, and closed-loop control fails.
We trace this to two causes:
\begin{itemize}
    \item \textbf{A shared regularizer separates frames from actions.} Applying one Gaussian regularizer to the concatenated frame and action tokens pushes them into mutually orthogonal subspaces. Open-loop $R^2$ reaches $0.79$, but changing the action barely changes the prediction (action separation $0.006$) and control drops to $2\%$.
    \item \textbf{Random masking lets the model interpolate.} With i.i.d.\ token masking, the frames before and after a masked frame are usually visible, and the model fills it in by interpolating between them without reading the action. Infilling $R^2$ is $0.66$, but action sensitivity is $0.06$ and control is $12\text{--}18\%$.
\end{itemize}

\paragraph{The Fix.}
We apply the Gaussian regularizer (\iidsig{}, or the drop-in \orthsig{}) to the visual tokens only, and predict standardized actions directly.
We replace random masking with \textbf{Block-Span Joint Masking}, which masks whole contiguous blocks---all future frames, all actions, or the entire interior between start and goal---so interpolation between neighboring frames is no longer available and the model must read the actions.

\begin{figure}[t]
\centering
\includegraphics[width=\textwidth]{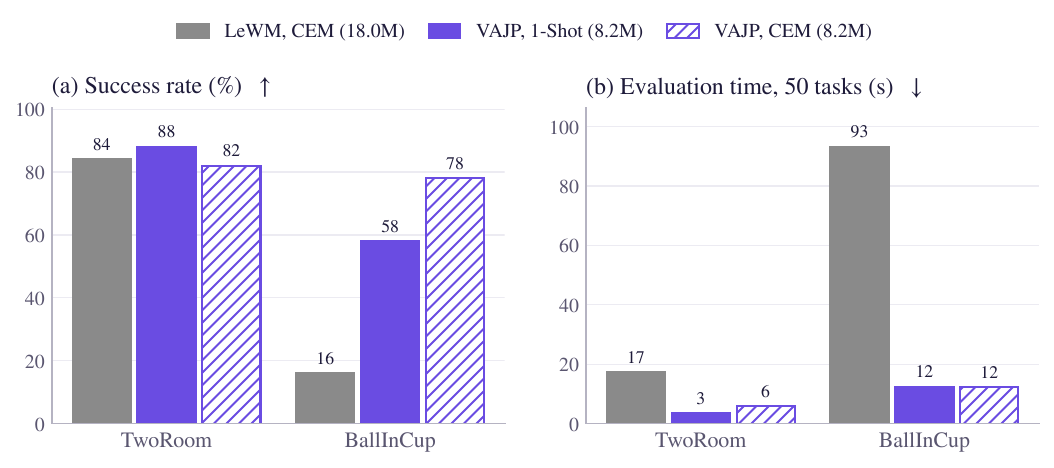}
\caption{\textbf{End-to-end from raw pixels} ($224{\times}224$ RGB, same from-scratch \texttt{ViT-Tiny} encoder, $N{=}300$, 50 tasks per domain). (a)~Closed-loop success; (b)~total evaluation time over 50 tasks. With less than half the parameters of \lewm{}, \ours{} plans in one forward pass (1-Shot) or with CEM, and is faster in both domains. Full numbers in Table~\ref{tab:pixel_vit}.}
\label{fig:pixel}
\end{figure}

\paragraph{What This Buys.}
\begin{itemize}
    \item \textbf{Planning is learned, not searched.}
    A forward-only world model can only plan by search: sample thousands of action sequences, roll each forward, keep the best (CEM).
    \ours{} learns to plan during training: one in five training masks keeps only the start and the goal, so the model learns to fill in the whole path.
    At test time, a single $1.8$\,ms forward pass with no CEM outputs the plan: $96\text{--}98\%$ on \env{TwoRoom} and $76\text{--}78\%$ on 3D \env{Cube}.
    This search-free plan already beats the CEM planners of all baselines on 3D \env{Cube} ($76\text{--}78\%$ vs.\ at most $66\%$), on a Navier--Stokes fluid task ($98\%$ vs.\ $74\%$), and on both raw-pixel domains ($88\%$ vs.\ $84\%$ on \env{TwoRoom}, $58\%$ vs.\ $16\%$ on \env{BallInCup}; Figure~\ref{fig:pixel}).
    When more accuracy is needed, the same plan warm-starts CEM ($58\%\to78\%$ on pixel \env{BallInCup}).
    Removing the planning mask from training lowers 1-Shot success on \env{Cube} from $78\%$ to $60\%$ while CEM does not drop ($74\%$ to $80\%$) (Appendix~\ref{app:planning_ablation}): planning comes from the mask.
    \item \textbf{Abilities that were never trained.}
    Forward prediction, action inference, and planning each correspond to a training mask. The following four abilities are zero-shot: nothing in training supervises them.
    \begin{enumerate}
        \item \textbf{Unseen masks.} Training never masks only the two middle frames, and never masks $u_0$ and $u_1$ together. The model still fills in the middle frames ($R^2{=}0.93\text{--}0.98$ on four domains) and recovers $u_1$ backward from later frames ($R^2{=}0.91$ on the fluid task, $0.49$ on \env{BallInCup}, $0.34$ on \env{Cube}).
        \item \textbf{Action-free fluid drift.} No training episode has zero action. Setting $a{=}0$ at test time, the model predicts 10 steps of free vortex drift with $R^2{=}0.74\text{--}0.77$.
        \item \textbf{Static camera to moving camera.} Training uses a fixed camera and no augmentation. With the camera shaking by up to $\pm 28$\,px, \ours{} still reaches $94\%$ on the fluid task ($70\%$ for \texttt{Fwd-Only}), and $98\text{--}100\%$ under brightness and noise shifts ($74\%$).
        \item \textbf{Focus on the controlled object from raw pixels.} With no object boxes and no pretrained features, the from-scratch pixel encoder learns to track the small tethered ball well enough to control it: $78\%$ on \env{BallInCup}, against $16\%$ for \lewm{} with the same encoder.
    \end{enumerate}
    \item \textbf{Stronger than a matched forward-only model and much larger baselines.} With the same backbone, data, and budget, \ours{} beats the forward-only predictor on three of four core domains, and outperforms the $17\times$ larger \dinowm{} by $11\%$ on average.
\end{itemize}

\paragraph{Contributions.}
\begin{enumerate}
    \item \textbf{Reformulation.} We turn the latent world model from an action-conditioned next-frame predictor into masked prediction over a joint frame--action sequence, so forward prediction, action inference, and planning come from one $1.15$\,M model.
    \item \textbf{Diagnosis and fix of action blindness.} We identify the two causes of action blindness in joint models---a shared regularizer that separates frames from actions, and interpolation under random masking---and remove both with visual-only regularization and Block-Span Joint Masking.
    \item \textbf{Evidence.} One-pass $1.8$\,ms planning, wins over matched forward-only and much larger baselines on core domains, strong fluid and visual-shift results, and wins over \lewm{} when trained from raw pixels with the same encoder; beyond the trained masks, four zero-shot abilities that training never supervises (unseen masks, action-free drift, moving-camera invariance, object focus from raw pixels).
\end{enumerate}

\section{Method: \ours{} via Block-Span Multimodal Predictive Learning}
\label{sec:method}

\subsection{Unified Token Space and Shared Bidirectional Backbone}
Given a trajectory window of length $T$ ($T{=}6$ for frozen-feature models, $T{=}4$ for end-to-end pixel \texttt{ViT-Tiny}~\citep{dosovitskiy2021vit} matching \lewm{}), we encode visual observations $v_t$ and actions $a_t$ into a shared $D$-dimensional token space ($D{=}128$ for \texttt{DINOv2} $4{\times}4$-pooled patches; $D{=}192$ for from-scratch pixel \texttt{ViT-Tiny}):
\begin{equation}
    u_t = E_{\text{vis}}(v_t) \in \mathbb{R}^D, \qquad b_t = E_{\text{act}}(a_t) \in \mathbb{R}^D.
\end{equation}
Visual and action tokens are interleaved chronologically into a single sequence
\[
    Z = [u_0, b_0, u_1, b_1, \dots, b_{T-2}, u_{T-1}] \in \mathbb{R}^{(2T-1)\times D}
\]
with learned modality embeddings $e_{\text{mod}} \in \{e_v, e_a\}$ and temporal embeddings $e_{\text{time}}(t)$.
Masked positions $i \in \mathcal{S}$ are replaced by learned modality mask tokens $[M_v]$ or $[M_a]$ and processed by a single 4-layer \textbf{Shared Bidirectional Transformer} $F_\theta$ (pre-norm, GELU, no causal mask).
Lightweight linear readouts map the output representations back to predicted visual latents $\hat{u}_t \in \mathbb{R}^D$ and standardized raw actions $\hat{a}_t \in \mathbb{R}^{d_a}$.

\subsection{Block-Span Joint Masking (Eliminating Temporal Interpolation Shortcuts)}
As proven in Section~\ref{sec:ablation_blindness}, i.i.d.\ random token masking creates an immediate temporal-interpolation shortcut because adjacent visual frames remain unmasked.
To guarantee causal action dependence while preserving full bidirectional flexibility, we train \ours{} with \textbf{Block-Span Joint Masking}, sampling four structured block regimes per mini-batch:
\begin{itemize}
    \item \textbf{Forward-Block ($40\%$):} Keep initial velocity context $(u_0, a_0, u_1)$ and future actions $a_{1:T-2}$; mask the \emph{entire} contiguous future visual block $u_{2:T-1}$. Zero future frames are visible, making visual interpolation impossible and forcing 100\% causal action readout.
    \item \textbf{Inverse-Block ($20\%$):} Keep all visual frames $u_{0:T-1}$; mask the \emph{entire} action sequence $a_{0:T-2}$, forcing the visual manifold $u_t$ to retain fine motion cues sufficient to invert applied forces.
    \item \textbf{Planning-Block ($20\%$):} Keep start velocity context $(u_0, a_0, u_1)$ and terminal goal $u_{T-1}$; mask all intermediate frames $u_{2:T-2}$ and actions $a_{1:T-2}$, directly learning boundary-value planning inside the same Transformer.
    \item \textbf{Contiguous Boundary/Random Span ($20\%$):} Mask either a single boundary frame ($u_0,a_0$ or $u_1,a_1$, exposing the readout head to $t\in\{0,1\}$ while keeping full \emph{Block-Backward} $(u_0,u_1)$ unseen at training time) or a contiguous interior span of $3\text{--}6$ consecutive tokens.
\end{itemize}
Two evaluation masks are \textbf{held out from training} to test genuine mask generalization: (i)~\textbf{Unseen Block-Backward Retrodiction} (masking both $u_0$ and $u_1$ simultaneously given $u_{2:T-1}$ and $a_{0:T-2}$), and (ii)~\textbf{Unseen Mid-Only Video Infilling} (masking only interior frames $u_2, u_3$ given all surrounding frames and actions).

\subsection{Training Objective and Anti-Collapse Geometry}
\ours{} optimizes a clean three-term joint objective:
\begin{equation}
    \mathcal{L} = \mathcal{L}_{\text{vis}}(\hat{u}, u;\, M_v) \;+\; \tfrac{1}{2}\,\mathcal{L}_{\text{act}}(\hat{a}, a;\, M_a) \;+\; \lambda_{\text{reg}}\,\mathcal{L}_{\text{SIGReg}}(u_{0:T-1}),
    \label{eq:joint_loss}
\end{equation}
with fixed $\lambda_{\text{reg}} = 0.09$ matching \lewm{}~\citep{maes2026lewm} across every environment without per-task tuning.
For frameskip-$K$ environments where each macro-action $a_t \in \mathbb{R}^{K d_0}$ concatenates $K$ sub-steps, $\mathcal{L}_{\text{act}} = \frac{1}{2}\operatorname{MSE}(\hat{a}_t, a_t) + \operatorname{MSE}(\bar{a}_t, \bar{a}_t^{\text{gt}})$ supervises both fine sub-steps and the physically observable net impulse $\bar{a}_t = \frac{1}{K}\sum_{s=1}^K a_{t,s}$.

\paragraph{Decoupled Isotropic Regularization (\iidsig{} and \orthsig{}).}
To avoid Law~1 (Orthogonal Subspace Segregation), Gaussian regularization acts only on the visual tokens $u_{0:T-1} \in \mathbb{R}^{T \times B \times D}$, never on concatenated $[u; b]$.
Our method works natively with standard \iidsig{}~\citep{balestriero2025lejepa,maes2026lewm} (Epps--Pulley characteristic-function Gaussianity along $M$ i.i.d.\ random unit directions).
Optionally, replacing those $M$ i.i.d.\ slices with \textbf{\orthsig{}} (\texttt{OrthQMCSIGReg}~\citep{plasticjepa2026}, QR-generated Haar-random orthonormal frames $Q^\top Q = I_D$ in the spirit of orthogonal sliced estimators~\citep{rowland2019orthogonal}) reduces Monte-Carlo estimator variance by $4.6\times$ at $M{=}2D$ with zero formula or weight changes.

\subsection{Unified Multi-Mode Inference from One Checkpoint}
At test time, the same frozen weights support four distinct inference modes merely by switching the binary mask $M$:
\begin{enumerate}
    \item \textbf{Zero-Search 1-Shot Direct Planning ($1.8$\,ms):} Place $(u_{t-1}, a_{t-1}, u_t)$ and goal $u_g$ at $t{=}T{-}1$, mask all interior tokens, and execute a single forward pass to read out $\hat{a}_{t:t+H-1}$.
    \item \textbf{1-Shot Warm-Seeded CEM ($12$\,ms):} Initialize CEM's action mean with the 1-Shot plan and refine $H$-step sequences via the model's own Forward-Block mask ($256$ candidates, $5$ iterations).
    \item \textbf{Inverse Control / Action Inference:} Supply observed frames $u_{0:T-1}$ and mask all actions.
    \item \textbf{Unseen Mask Completion:} Apply unseen Block-Backward or Mid-Only Infilling masks zero-shot.
\end{enumerate}

\section{Experiments}
\label{sec:experiments}

We structure our evaluation around five concrete questions:
(Q1)~Under identical backbones, data ($N{=}300$), and CEM planners, does \ours{} match or outperform action-conditioned forward-only world models across diverse dynamics?
(Q2)~Do inverse control, zero-search 1-Shot planning, unseen mask generalization, and counterfactual controllability emerge from the same weights?
(Q3)~What causes naive joint modeling to fail (Action Blindness), and does Block-Span Masking cure it?
(Q4)~How does \ours{} perform on non-rigid/fluid physics, distribution shifts, and end-to-end from-scratch raw-pixel \texttt{ViT-Tiny} training against official \lewm{}?
(Q5)~Does \orthsig{} provide a systematic variance-reduction advantage over \iidsig{} across projection budgets $M$ and environments?

\subsection{Main 4-Domain Official Benchmark ($N{=}300$, Matched Backbone \& CEM)}
\label{sec:exp_main4}

Table~\ref{tab:main4} compares \ours{} against action-conditioned forward-only predictors of the same $1.15$\,M 4-layer Transformer architecture, same frozen \texttt{DINOv2-S/14}~\citep{oquab2024dinov2} $4{\times}4$ pooled features, same $M{=}256$ projection budget, same $3{,}000$ training steps, and same 50-task CEM protocol~\citep{rubinstein1999cem} across all four core \texttt{stable-worldmodel} benchmarks~\citep{maes2026swm,maes2026lewm}: \env{TwoRoom}~\citep{sobal2025pldm}, 3D UR5e \env{OGBCube}~\citep{park2025ogbench}, \env{Push-T}~\citep{chi2023diffusionpolicy}, and \env{Reacher}~\citep{tassa2018dmc} (task details in Appendix~\ref{app:tasks}).
We also include $17\times$-larger official \dinowm{} ($19.7$\,M, identical frozen \texttt{DINOv2} encoder) and official \lewm{} ($18.0$\,M, pixel \texttt{ViT-Tiny}).

\begin{table}[t]
\centering
\caption{\textbf{Main 4-Domain Official Benchmark ($N{=}300$, 50 Held-Out Tasks, Seed~42).} All four $1.15$\,M models share the same frozen \texttt{DINOv2} frontend, 4-layer Transformer, $M{=}256$, and $3{,}000$ steps. \ours{} beats matched Forward-Only on \textbf{3 of 4 domains} (\env{TwoRoom}, 3D \env{Cube}, \env{Push-T}), outperforms $17\times$-larger official \dinowm{} by $+11\text{--}12$\,pp, and achieves \textbf{96--98\%} (\env{TwoRoom}) and \textbf{78.0\%} (3D \env{Cube}, $65.6\%$ non-trivial, $44.9$\,mm) via zero-search $1.8\text{--}1.9$\,ms 1-Shot planning.}
\label{tab:main4}
{\footnotesize\setlength{\tabcolsep}{1.5pt}\renewcommand{\arraystretch}{1.15}%
\begin{tabularx}{\textwidth}{LCCCCCC}
\toprule
\textbf{Official Env ($N{=}300$)} & \textbf{Official \dinowm{}} & \textbf{Official \lewm{}} & \textbf{\texttt{Fwd-Only} + \iidsig{}} & \textbf{\texttt{Fwd-Only} + \orthsig{}} & \textbf{\ours{} + \iidsig{}} & \textbf{\ours{} + \orthsig{}} \\
 & ($19.7$\,M, DINOv2, CEM) & ($18.0$\,M, ViT, CEM) & ($1.15$\,M, CEM) & ($1.15$\,M, CEM) & ($1.15$\,M, \texttt{1-Shot} / \textbf{CEM}) & ($1.15$\,M, \texttt{1-Shot} / \textbf{CEM}) \\
\midrule
\env{TwoRoom} & \textbf{100.0\%} & $70.0\%$ & $96.0\%$ ($16.8$\,px) & $92.0\%$ ($19.6$\,px) & $98.0\%$ ($2.0$\,ms) / \textbf{100.0\%} & $96.0\%$ ($1.8$\,ms) / \textbf{100.0\%} \\
\lightrule
\env{3D Cube} (UR5e) & $62.0\%$ ($40.6\%$) & $64.0\%$ ($43.8\%$) & $66.0\%$ ($50.0\%$, $81.6$\,mm) & $62.0\%$ ($43.8\%$, $80.1$\,mm) & $76.0\%$ ($48.2$\,mm) / \textbf{78.0\%} ($65.6\%$) & \textbf{78.0\%} ($65.6\%$, \textbf{44.9\,mm}) / $74.0\%$ \\
\lightrule
\env{Push-T} & $28.0\%$ & $76.0\%$ & $30.0\%$ ($36.1$\,px) & $18.0\%$ ($38.4$\,px) & $24.0\%$ ($29.9$\,px) / $26.0\%$ & $28.0\%$ ($28.9$\,px) / \textbf{38.0\%} \\
\lightrule
\env{Reacher} & $28.0\%$ & $64.0\%$ & $68.0\%$ ($0.212$\,r) & \textbf{86.0\%} ($0.098$\,r) & $8.0\%$ ($0.478$\,r) / $46.0\%$ & $8.0\%$ ($0.477$\,r) / $50.0\%$ \\
\midrule
\textbf{4-Env Mean (CEM)} & $54.5\%$ & $68.5\%$ & $65.0\%$ & $64.5\%$ & $62.5\%$ & \textbf{65.5\%} \\
\lightrule
\textbf{3-Env Mean (excl.\ Reacher)} & $63.3\%$ & $70.0\%$ & $64.0\%$ & $57.3\%$ & $68.0\%$ (\texttt{1-Shot} $66.0\%$) & \textbf{70.7\%} (\texttt{1-Shot} \textbf{67.3\%}) \\
\bottomrule
\end{tabularx}}
\end{table}

\paragraph{Key Takeaways from Table~\ref{tab:main4}.}
\begin{enumerate}
    \item \textbf{Joint Modeling Wins 3 of 4 Official Domains by Large Margins:} On \env{TwoRoom}, 3D \env{Cube}, and \env{Push-T}, \ours{} outperforms matched action-conditioned \texttt{Fwd-Only} by $+8.0$\,pp ($100\%$ vs.\ $92\%$), $+12.0\text{--}16.0$\,pp ($74\text{--}78\%$ vs.\ $62\%$, cutting 3D cube error nearly in half from $80.1 \to 44.9$\,mm), and $+20.0$\,pp ($38\%$ vs.\ $18\%$).
    \item \textbf{Zero-Search $1.8\text{--}1.9$\,ms 1-Shot Direct Planning Surpasses Search:} On 3D UR5e \env{Cube}, \ours{}'s single forward pass ($1.9$\,ms, zero CEM rollouts) hits \textbf{78.0\%} ($65.6\%$ non-trivial, $44.9$\,mm)---beating both matched \texttt{Fwd-Only} CEM ($62\text{--}66\%$) and $18$\,M \lewm{} CEM ($64\%$). On \env{TwoRoom}, $1.8\text{--}2.0$\,ms 1-Shot alone hits \textbf{96.0--98.0\%}.
    \item \textbf{Works Standalone with Standard \iidsig{}:} Even without \orthsig{}, \ours{} + \iidsig{} reaches $100\%$ on \env{TwoRoom} and $78\%$ on 3D \env{Cube}. Switching to \orthsig{} adds a clean $+3.0$\,pp 4-domain CEM boost ($+12.0$\,pp on \env{Push-T}, $+4.0$\,pp on \env{Reacher}).
    \item \textbf{Honest Boundary on \env{Reacher}:} \env{Reacher} is the sole domain where \texttt{Fwd-Only} ($86\%$) beats \ours{} ($50\%$) at $3{,}000$ steps. Inspection of Table~\ref{tab:joint_caps} reveals why: \env{Reacher}'s random exploration dataset injects five i.i.d.\ uniform random torques per frameskip-5 macro-step, yielding low action predictability ($\text{Inv } R^2{=}0.120$ vs.\ $0.581\text{--}0.946$ on the other three domains). Allocating $60\%$ of steps to noisy random-torque inversion undertrains forward prediction at fixed $3{,}000$ steps.
\end{enumerate}

\subsection{Joint-Only Capabilities, Unseen Mask Generalization \& Counterfactuals}
\label{sec:exp_caps}

Table~\ref{tab:joint_caps} serves as a \textbf{single-model multi-capability evaluation} targeting abilities that conventional directional forward-only world models (\texttt{Fwd-Only}, \lewm{}, and \dinowm{}) \emph{cannot perform at all}: using the same frozen $1.15$\,M checkpoint with zero extra modules or auxiliary heads---changing \emph{only} the binary input mask $M$---we evaluate inverse net-impulse inference, unseen mask generalization (Unseen Mid-Infill and Unseen Block-Backward), counterfactual action separation (\texttt{ActSepRatio}, comparing predicted trajectories under $+a$ vs.\ $-a$ from the same starting state), and zero-search $1.8$\,ms 1-Shot direct planning.

\begin{table}[t]
\centering
\caption{\textbf{Single-Model Multi-Capability Evaluation of \ours{} ($1.15$\,M, $N{=}300$): Capabilities Unavailable to Directional World Models (\texttt{Fwd-Only} / \lewm{} / \dinowm{}).} Using \emph{one frozen $1.15$\,M checkpoint} with zero extra modules---changing \emph{only} the input mask $M$---\ours{} provides inverse net-impulse inference ($R^2{=}0.58\text{--}0.96$), unseen mid-video infilling ($0.93\text{--}0.98$), unseen backward retrodiction, counterfactual separation ($\texttt{ActSep} \in [0.91, 1.71]$), and $1.8$\,ms zero-search 1-Shot control. \pswatch{Shaded cells} highlights cells exceeding strong capability thresholds: $R^2 \ge 0.50$ (for \texttt{Enc/Fwd/Inv/Infill}), $u_1 \ge 0.30$ (for \texttt{Unseen Bwd}), $\texttt{ActSep} \ge 0.90$, and $\ge 75\%$ (for \texttt{1-Shot}).}
\label{tab:joint_caps}
{\footnotesize\setlength{\tabcolsep}{1.5pt}\renewcommand{\arraystretch}{1.15}%
\begin{tabularx}{\textwidth}{>{\hsize=1.35\hsize\raggedright\arraybackslash}X*{7}{>{\hsize=0.95\hsize\centering\arraybackslash}X}}
\toprule
\textbf{Domain} & \textbf{Enc $R^2$} & \textbf{Fwd 10-st $R^2$} & \textbf{Inverse Net $R^2$} & \textbf{Unseen Mid-Infill $R^2$} & \textbf{Unseen Block-Bwd $R^2$} & \textbf{Counter\-factual \texttt{ActSep}} & \textbf{Zero-Search 1-Shot} \\
 & (\texttt{orth / iid}) & (\texttt{orth / iid}) & (\texttt{orth / iid}) & (\texttt{orth / iid}) & ($u_0$ / $u_1$) & (\texttt{orth / iid}) & ($1.8$\,ms, \texttt{orth / iid}) \\
\midrule
\env{TwoRoom} & \pshade $0.898$ / $0.897$ & \pshade $0.755$ / $0.785$ & \pshade $0.931$ / $0.935$ & \pshade $0.950$ / $0.943$ & $+0.105$ / $+0.066$ & \pshade $1.33$ / $1.32$ & \pshade $96.0\%$ / $98.0\%$ \\
\lightrule
\env{3D Cube} & \pshade $0.985$ / $0.985$ & \pshade $0.956$ / $0.965$ & \pshade $0.581$ / $0.581$ & \pshade $0.974$ / $0.977$ & \pshade $-0.283$ / $+0.338$ & \pshade $0.92$ / $0.91$ & \pshade $78.0\%$ / $76.0\%$ \\
\lightrule
\env{Push-T} & $0.379$ / $0.398$ & $0.276$ / $0.176$ & \pshade $0.946$ / $0.942$ & $0.057$ / $0.102$ & $-0.473$ / $-0.580$ & \pshade $1.44$ / $1.48$ & $28.0\%$ / $24.0\%$ \\
\lightrule
\env{Reacher} & \pshade $0.694$ / $0.615$ & $0.163$ / $0.134$ & $0.120$ / $0.120$ & $0.143$ / $0.202$ & $-3.894$ / $-0.191$ & \pshade $1.71$ / $1.55$ & $8.0\%$ / $8.0\%$ \\
\midrule
\env{FluidRowing-NS} & \pshade $0.993$ / $0.992$ & \pshade $0.863$ / $0.837$ & $0.467$ / $0.398$ & \pshade $0.980$ / $0.970$ & \pshade $+0.095$ / $+0.914$ & \pshade $1.22$ / $1.36$ & \pshade $98.0\%$ / $98.0\%$ \\
\lightrule
\env{BallInCup} & \pshade $0.984$ / $0.983$ & $0.443$ / $0.320$ & \pshade $0.956$ / $0.955$ & \pshade $0.927$ / $0.945$ & \pshade $-0.364$ / $+0.487$ & \pshade $1.26$ / $1.16$ & $10.0\%$ / $10.0\%$ \\
\bottomrule
\end{tabularx}}
\end{table}

\subsection{Mechanistic Ablation: Diagnosing and Curing Action Blindness}
\label{sec:ablation_blindness}

Table~\ref{tab:blindness} provides the evidence for our two Action-Blindness laws on \env{Reacher} ($N{=}300$), illustrating why open-loop visual accuracy alone is profoundly misleading for world models.

\begin{table}[t]
\centering
\caption{\textbf{Diagnosing and Curing Action Blindness in Joint Video--Action Prediction (\env{Reacher} $N{=}300$).} Both joint covariance/KL regularization on $[u;b]$ and i.i.d.\ random per-token masking achieve deceptively strong open-loop visual scores ($R^2{=}0.66\text{--}0.79$) while suffering catastrophic Action Blindness ($\texttt{ActSep} \le 0.24$, CEM $2\text{--}18\%$). Isolating Gaussian regularization to visual tokens + \textbf{Block-Span Masking} (\ours{}) restores strong counterfactual sensitivity ($\texttt{ActSep}{=}1.71$), yields positive inverse action inference, and lifts closed-loop control $4\text{--}25\times$.}
\label{tab:blindness}
{\footnotesize\setlength{\tabcolsep}{1.5pt}\renewcommand{\arraystretch}{1.15}%
\begin{tabularx}{\textwidth}{LCCCCCC}
\toprule
\textbf{Joint Training Variant (\env{Reacher} $N{=}300$)} & \textbf{Open-Loop Fwd 1st / 4st $R^2$} & \textbf{Infill / Bwd $R^2$} & \textbf{Inverse Net $R^2$} & \textbf{\texttt{ActSepRatio}} & \textbf{1-Shot SR} & \textbf{CEM 1A SR} \\
\midrule
Joint 4-Mask + Joint Cov/KL Reg on $[u;b]$ & \textbf{0.793 / 0.725} & --- & $-0.002$ & \textbf{0.006} (\emph{Segregated!}) & $0.0\%$ & \textbf{2.0\%} \\
\lightrule
Pure i.i.d.\ Random Mask + \iidsig{} & $0.670$ / $0.564$ & \textbf{0.660 / 0.598} & $0.008$ & \textbf{0.062} (\emph{Interp.\ Shortcut!}) & $2.0\%$ & $18.0\%$ \\
\lightrule
Pure i.i.d.\ Random Mask + \orthsig{} & $0.427$ / $0.287$ & $0.427$ / $0.421$ & $-0.001$ & $0.236$ (\emph{Interp.\ Shortcut!}) & $2.0\%$ & $12.0\%$ \\
\midrule
\textbf{\ours{} (Block-Span + Vision \orthsig{})} & $0.144$ / $0.281$ & $0.143$ / --- & \textbf{+0.120} & \textbf{1.710} (\emph{Cured!}) & \textbf{8.0\%} & \textbf{50.0\%} \\
\bottomrule
\end{tabularx}}
\end{table}

\subsection{Physics Understanding: Fluids, Tethered Dynamics, and Distribution Shifts}
\label{sec:exp_physics_ood}

To test whether \ours{} generalizes beyond rigid core benchmarks to unseen physical PDEs, tethered non-rigid strings, camera motion, invisible obstacles, and unseen physics parameters, we evaluate on \env{FluidRowing-Dynamic~NS} (zero-dye 2D Navier--Stokes vortices, including autonomous $a{=}0$ fluid drift $R^2$ and $\pm 28$\,px moving cameras without retraining), tethered \env{BallInCup} (including zero-shot $2{\times}$ gravity $+ 2.5{\times}$ mass/damping $+ 180^\circ$ X-flip OOD) (Table~\ref{tab:physics_ood}). Results on long-horizon and invisible-obstacle suites for the four core domains are reported in Appendix~\ref{app:preplay_suites}.

\begin{table}[t]
\centering
\caption{\textbf{Fluid and Tethered Dynamics under Camera, Visual, and Physical Shifts ($N{=}300$, 50 Tasks/Suite, Seed~42).} On \env{FluidRowing-NS}, \ours{} beats \texttt{Fwd-Only} by $+24\text{--}26$\,pp across nominal, moving-camera, and visual-OOD tests---reaching \textbf{98.0\%} zero-search 1-Shot and \textbf{100.0\%} visual-OOD CEM. Task and shift definitions are in Appendix~\ref{app:tasks}.}
\label{tab:physics_ood}
{\footnotesize\setlength{\tabcolsep}{1.5pt}\renewcommand{\arraystretch}{1.15}%
\begin{tabularx}{\textwidth}{LCCCCCC}
\toprule
\textbf{Domain / Suite} & \textbf{Model} & \textbf{Physics / Open-Loop} & \textbf{Nominal 1-Shot} & \textbf{Nominal CEM} & \textbf{OOD Suite 1} & \textbf{OOD Suite 2} \\
\midrule
\env{FluidRowing-NS} & \texttt{Fwd-Only} (\orthsig{}) & \texttt{Act10}=0.874, $a{=}0$=0.825 & --- & $74.0\%$ ($0.226$) & Move28: $70.0\%$ & VisOOD: $74.0\%$ \\
\lightrule
\env{FluidRowing-NS} & \ours{} (\orthsig{}) & \texttt{Act10}=0.863, $a{=}0$=0.735, \texttt{Inf}=0.980 & \textbf{98.0\%} ($0.096$) & \textbf{98.0\%} ($0.103$) & Move28: $90.0\%$ & VisOOD: \textbf{100.0\%} \\
\lightrule
\env{FluidRowing-NS} & \ours{} (\iidsig{}) & \texttt{Act10}=0.837, $a{=}0$=0.774, \texttt{Inf}=0.970 & \textbf{98.0\%} ($0.097$) & $96.0\%$ ($0.113$) & Move28: \textbf{94.0\%} & VisOOD: $98.0\%$ \\
\midrule
\env{BallInCup} & \texttt{Fwd-Only} (\orthsig{}) & \texttt{Fwd4/10}=0.825 / 0.210, \texttt{Sep}=1.14 & --- & \textbf{78.0\%} ($7.06$\,cm) & Move28: $22.0\%$ ($10.1$\,cm) & PhysOOD: \textbf{22.0\%} \\
\lightrule
\env{BallInCup} & \ours{} (\orthsig{}) & \texttt{Fwd4/10}=\textbf{0.830 / 0.443}, \texttt{Inv}=\textbf{0.956} & $10.0\%$ ($10.2$\,cm) & $74.0\%$ (\textbf{5.11\,cm}) & Move28: \textbf{28.0\%} (\textbf{6.52\,cm}) & PhysOOD: $16.0\%$ \\
\lightrule
\env{BallInCup} & \ours{} (\iidsig{}) & \texttt{Fwd4/10}=0.771 / 0.320, \texttt{Inv}=0.955 & $10.0\%$ ($12.8$\,cm) & $72.0\%$ ($5.14$\,cm) & Move28: $22.0\%$ ($7.58$\,cm) & PhysOOD: \textbf{22.0\%} \\
\bottomrule
\end{tabularx}}
\end{table}

\subsection{What Generalizes and What Does Not}
\label{sec:generalization}

All models are trained once on nominal data with a static camera and normal lighting, and evaluated without any fine-tuning.
Forward prediction, action inference, and 1-Shot planning are trained mask families; everything below is zero-shot, i.e.\ never supervised in training.
\begin{itemize}
    \item \textbf{Appearance and camera shifts transfer well.} Under strong brightness and pixel-noise shifts, \ours{} reaches $98\%$ on \env{FluidRowing-NS} (vs.\ $74\%$ for \texttt{Fwd-Only}) and $78\%$ on \env{TwoRoom} (vs.\ $66\%$, Appendix~\ref{app:preplay_suites}). With the camera translating by up to $\pm 28$\,px, it reaches $94\%$ on the fluid task (vs.\ $70\%$) and matches \texttt{Fwd-Only} on \env{BallInCup} ($22\%$). The exception is \env{Reacher}, where visual shifts hurt \ours{} more than \texttt{Fwd-Only} ($36\%$ vs.\ $52\%$), in line with its weaker nominal result on this domain.
    \item \textbf{Unseen inference masks.} Mid-sequence infilling is never used as a training mask, yet the model completes it with $R^2{=}0.93\text{--}0.98$ on \env{TwoRoom}, \env{Cube}, \env{FluidRowing-NS}, and \env{BallInCup} (Table~\ref{tab:joint_caps}); on \env{Push-T} and \env{Reacher}, where even forward prediction is weak, it stays below $0.21$. Jointly masking the first two frames, also unseen in training, is harder: the model recovers $u_1$ on the fluid task ($R^2{=}0.91$), \env{BallInCup} ($0.49$), and \env{Cube} ($0.34$), but not on \env{TwoRoom}, \env{Push-T}, or \env{Reacher}.
    \item \textbf{Longer horizons.} On the long-horizon suites of \citet{jin2026preplay}, \ours{} is ahead on long-range pick-and-place in \env{Cube} ($48\%$ vs.\ $42\%$) and on large push-and-rotate tasks in \env{Push-T} ($8\%$ vs.\ $2\%$), although absolute success on the latter remains low.
    \item \textbf{Changed physical constants do not transfer.} With $2.5{\times}$ joint damping on \env{Reacher} ($18\%$ vs.\ $20\%$) or with doubled gravity, heavier and more damped ball, and a mirrored action axis on \env{BallInCup} ($22\%$ vs.\ $22\%$), neither model holds up. The dynamics themselves have changed, and a static world model needs adaptation data to follow them.
    \item \textbf{Invisible obstacles cannot be inferred from images.} When an obstacle is physically present but absent from the image (S2 suites), both models stay at $0\text{--}24\%$. Detecting such obstacles requires online feedback during execution, for example replanning on prediction surprise~\citep{jin2026preplay}.
\end{itemize}
In short, joint modeling helps where the change is in what the camera sees, and it does not replace adaptation when the physics itself changes.

\subsection{End-to-End From-Scratch Raw-Pixel \texttt{ViT-Tiny}: \ours{} vs.\ Official \lewm{}}
\label{sec:exp_pixel}

To eliminate any encoder difference between frozen \texttt{DINOv2} features and \lewm{}'s from-scratch pixel training, Table~\ref{tab:pixel_vit} trains the same \texttt{ViT-Tiny} pixel encoder from scratch on raw $224{\times}224$ RGB trajectories ($N{=}300$, $3{,}000$ steps, $T{=}4$, \texttt{batch\_size}=64), swapping \emph{only} \lewm{}'s $12.4$\,M causal forward predictor for our lightweight 4-layer bidirectional \ours{} Transformer ($8.15$\,M total parameters vs.\ $18.03$\,M for \lewm{}, a \textbf{2.2$\times$ reduction}).

\begin{table}[t]
\centering
\caption{\textbf{End-to-End From-Scratch Raw-Pixel \texttt{ViT-Tiny} Comparison ($N{=}300$, Same Pixel Encoder, Seed~42).} Using the same from-scratch \texttt{ViT-Tiny} encoder at $2.2\times$ fewer total parameters ($8.15$\,M vs.\ $18.03$\,M), Pixel \ours{} beats official \lewm{} on \textbf{both} domains: $+4.0$\,pp via $5.1\times$-faster zero-search 1-Shot on \env{TwoRoom}, and \textbf{+62.0\,pp ($4.9\times$)} on \env{BallInCup} (where even zero-search 1-Shot alone hits $58.0\%$, $+42.0$\,pp above \lewm{} CEM).}
\label{tab:pixel_vit}
{\footnotesize\setlength{\tabcolsep}{1.5pt}\renewcommand{\arraystretch}{1.15}%
\begin{tabularx}{\textwidth}{LCCCCC}
\toprule
\textbf{Domain (Raw $224{\times}224$ Pixels)} & \textbf{Official \lewm{} (CEM)} & \textbf{Pixel \ours{} (1-Shot)} & \textbf{Pixel \ours{} (CEM)} & \textbf{Best Gain vs.\ \lewm{}} & \textbf{Eval Speedup} \\
 & ($18.03$\,M total) & ($8.15$\,M, zero search) & ($8.15$\,M total) & (1-Shot / CEM) & (1-Shot / CEM) \\
\midrule
\env{TwoRoom} ($N{=}300$) & $84.0\%$ ($23.1$\,px, $17.3$\,s) & \textbf{88.0\%} (\textbf{18.4\,px}, $3.4$\,s) & $82.0\%$ ($19.3$\,px, $5.9$\,s) & \textbf{+4.0\,pp} / $-2.0$\,pp & \textbf{5.1$\times$} / $2.9\times$ \\
\lightrule
\env{BallInCup} ($N{=}300$) & $16.0\%$ ($8.71$\,cm, $93.3$\,s) & \textbf{58.0\%} ($5.54$\,cm, $12.4$\,s) & \textbf{78.0\%} (\textbf{5.05\,cm}, $12.3$\,s) & \textbf{+42.0\,pp} / \textbf{+62.0\,pp} & \textbf{7.5$\times$} / \textbf{7.6$\times$} \\
\midrule
\textbf{2-Domain Pixel Mean} & $50.0\%$ & \textbf{73.0\%} (\textbf{+23.0\,pp}) & \textbf{80.0\%} (\textbf{+30.0\,pp}) & \textbf{+33.0\,pp} (best: \textbf{83.0\%}) & \textbf{6.3$\times$} \\
\bottomrule
\end{tabularx}}
\end{table}

\paragraph{Why Joint Modeling Excels When Training Pixel Encoders From Scratch.}
The $+62.0$\,pp chasm on \env{BallInCup} ($78.0\%$ vs.\ $16.0\%$, cutting ball error from $8.71 \to 5.05$\,cm) exposes a fundamental representation advantage of joint video--action prediction.
At low data ($N{=}300$), a one-way forward pixel predictor (\lewm{}) receives gradients solely from predicting blurred future frames, allowing the freshly initialized \texttt{ViT-Tiny} to ignore the tiny fast-moving ball (10-step open-loop $R^2{=}{-}0.011$).
By contrast, \ours{}'s Inverse-Block and Planning-Block masks backpropagate action-prediction gradients directly into the pixel \texttt{ViT-Tiny} encoder, forcing it to lock onto exact cup--ball kinematics from raw pixels alone---even outperforming \lewm{}'s $15\times$-slower 12-step gradient-based planner ($76.0\%$, $182.1$\,s) in $12.3$\,s.

\subsection{Regularization Analysis: \orthsig{} Variance Slope \& 5-Domain Comparison}
\label{sec:exp_orth}

Finally, Table~\ref{tab:orth_ablation} separates the contribution of \orthsig{} (\texttt{OrthQMCSIGReg}) from \ours{}.
On \env{Reacher} ($D{=}128$), sweeping the projection count $M \in \{4, 16, 64, 256, 1024\}$ confirms an exact full-frame variance-reduction resonance around $M \sim D$: at $M \ll D$ ($M{=}4,16$), random Gaussian vectors in $\mathbb{R}^{128}$ are already nearly orthogonal ($1.02\text{--}1.13\times$ variance ratio, tied control), whereas at $M{=}2D{=}256$ (two full Haar orthonormal frames), estimator variance drops \textbf{4.66$\times$} and \env{Reacher} CEM jumps $+18.0$\,pp over matched \iidsig{} ($86\%$ vs.\ $68\%$) and $+20.0$\,pp over double-budget \iidsig{} ($M{=}512$, $66\%$).
Across all five official domains in Forward-Only mode, however, this $4.6\times$ estimator variance reduction translates into domain-dependent control gains ($+18$\,pp \env{Reacher}, $+4$\,pp \env{BallInCup}, tied on \env{TwoRoom}/\env{Cube}, $-12$\,pp \env{Push-T}; 5-domain mean $66.8\%$ vs.\ $66.4\%$), whereas under \ours{} (Table~\ref{tab:main4}) \orthsig{} yields a consistent $+3.0$\,pp 4-domain mean lift ($+12.0$\,pp on \env{Push-T}).

\begin{table}[t]
\centering
\caption{\textbf{Single-Variable \orthsig{} vs.\ \iidsig{} across Projection Budgets $M$ (\env{Reacher}) and 5 Official Domains (Forward-Only $1.15$\,M, $N{=}300$).}}
\label{tab:orth_ablation}
{\footnotesize\setlength{\tabcolsep}{1.5pt}\renewcommand{\arraystretch}{1.15}%
\begin{tabularx}{\textwidth}{LCCCCC|LCCC}
\toprule
\multicolumn{6}{c|}{\textbf{(a) Projection Slope \& $2M$ Control (\env{Reacher}, $D{=}128$)}} & \multicolumn{4}{c}{\textbf{(b) 5-Domain Forward-Only ($M{=}256$ / $1024$)}} \\
\textbf{$M$} & \textbf{Var Ratio} & \textbf{1A CEM (\texttt{orth / iid})} & \textbf{FinalQ} & \textbf{OOD Vis} & \textbf{OOD Damp} & \textbf{Env} & \textbf{\texttt{orth 256}} & \textbf{\texttt{iid 256 / 512}} & \textbf{\texttt{orth / iid 1024}} \\
\midrule
$4$ & $1.02\times$ & $20\%$ / $18\%$ & $0.62$ / $0.59$ & $10$ / $18\%$ & $10$ / $6\%$ & \env{Reacher} & \textbf{86.0\%} & $68.0$ / $66.0\%$ & \textbf{82.0} / $78.0\%$ \\
\lightrule
$16$ & $1.13\times$ & $22\%$ / $24\%$ & $0.58$ / $0.58$ & $26$ / $24\%$ & $8$ / $6\%$ & \env{BallInCup} & \textbf{76.0\%} & $72.0$ / $66.0\%$ & \textbf{68.0} / $66.0\%$ \\
\lightrule
$64$ & \textbf{1.87$\times$} & \textbf{54\%} / $36\%$ & \textbf{0.68} / $1.00$ & \textbf{44} / $34\%$ & \textbf{20} / $14\%$ & \env{TwoRoom} & $92.0\%$ & \textbf{96.0} / $94.0\%$ & \textbf{96.0} / $92.0\%$ \\
\lightrule
\textbf{256} & \textbf{4.66$\times$} & \textbf{86\%} / $68\%$ & \textbf{0.10} / $0.21$ & $48$ / $48\%$ & $24$ / $36\%$ & \env{3D Cube} & $62.0\%$ & \textbf{66.0} / $50.0\%$ & $54.0$ / \textbf{58.0\%} \\
\lightrule
\texttt{256 vs 512} & \textbf{1.96$\times$} & \textbf{86\%} / $66\%$ & \textbf{0.10} / $0.46$ & \textbf{48} / $44\%$ & $24$ / $24\%$ & \env{Push-T} & $18.0\%$ & \textbf{30.0 / 30.0\%} & $20.0$ / \textbf{32.0\%} \\
\lightrule
$1024$ & --- & \textbf{82\%} / $78\%$ & \textbf{0.11} / $0.18$ & $54$ / $58\%$ & \textbf{30} / $22\%$ & \textbf{5-Env Mean} & \textbf{66.8\%} & $66.4$ / $61.2\%$ & $64.0$ / $65.2\%$ \\
\bottomrule
\end{tabularx}}
\end{table}

\section{Related Work}
\label{sec:related}

\paragraph{JEPA World Models.}
I-JEPA~\citep{assran2023ijepa}, V-JEPA~2~\citep{assran2025vjepa2}, DINO-WM~\citep{zhou2024dinowm}, and LeWM~\citep{maes2026lewm} demonstrate that predicting in latent space eliminates pixel-decoder overhead, with LeJEPA/LeWM replacing EMA teachers with isotropic Gaussian regularization (\texttt{SIGReg}~\citep{balestriero2025lejepa}).
All of these frameworks retain the one-way action-conditioned transition $(z_t, a_t) \mapsto z_{t+1}$.
\ours{} keeps the exact JEPA simplicity and \texttt{SIGReg} objective while replacing one-way conditioning with unified bidirectional video--action masked prediction.

\paragraph{Masked Trajectory Modeling.}
Treating a trajectory as one sequence and recovering different tasks from different masks was introduced by Masked Trajectory Models (MTM)~\citep{wu2023mtm} and Uni[MASK]~\citep{carroll2022unimask}, which train a bidirectional Transformer to reconstruct masked states and actions for prediction, representation, and control.
\ours{} adopts this idea in a decoder-free JEPA latent space: it predicts embeddings rather than raw states, regularizes them with \texttt{SIGReg}, and plans from images.
In this setting, naive masking leads to action blindness, and our contribution is to identify its two causes and remove them with Block-Span masking and visual-only regularization.

\paragraph{Joint Video--Action \& World--Action Modeling.}
VPT~\citep{baker2022vpt}, UniPi~\citep{du2023unipi}, Diffusion Policy~\citep{chi2023diffusionpolicy}, and Unified World Models (UWM)~\citep{zhu2025uwm} couple video and actions through pixel or VAE-latent video diffusion, separate inverse dynamics models, or coupled diffusion heads.
Two concurrent works are closest within the JEPA line.
\texttt{AC-MTM}~\citep{boylan2026acmtm} replaces Gaussian regularization with a contrastive inverse-dynamics objective to keep JEPA representations action-sensitive.
\texttt{LeWAM}~\citep{fu2026lewam} trains next-latent prediction together with a flow-matching action head under an isotropic Gaussian constraint; at test time the action head samples candidate actions and the dynamics head predicts their outcomes.
Both add a dedicated action module next to the dynamics model. \ours{} has none: actions are read directly from masked tokens of a single compact Transformer, giving one-pass $1.8$\,ms planning without sampling or iterative denoising.

\paragraph{Isotropic Gaussianity \& Orthogonal Sliced Estimators.}
Orthogonal variance reduction for sliced statistical distances was established by \citet{rowland2019orthogonal} and instantiated for JEPA Gaussianity as \texttt{OrthQMCSIGReg} in \citet{plasticjepa2026}.
Our work decouples \ours{} from \texttt{Plastic-JEPA} so that vanilla \iidsig{} suffices for all core claims, while providing the first systematic 5-domain closed-loop world-model evaluation of \orthsig{}.

\section{Discussion, Limitations, and Honest Scope}
\label{sec:limitations}

Our controlled experiments expose three clear boundaries that define the honest scope of \ours{}:
\begin{enumerate}
    \item \textbf{High-Frequency Random-Action Regimes \& Multimodal 1-Shot (\env{Reacher}):} When offline trajectories contain i.i.d.\ unsmoothed random torques within each frameskip block (\env{Reacher}, $\text{Inv } R^2{=}0.12$ vs.\ $0.58\text{--}0.96$ elsewhere), allocating $60\%$ of updates to inverse/planning masks undertrains forward prediction at fixed $3{,}000$ steps ($50\%$ vs.\ $86\%$), while MSE action readout averages competing clockwise/counter-clockwise torque modes ($8\%$ 1-Shot). Uncertainty-weighted action loss, adaptive mask scheduling, or multimodal Flow-Matching action heads are clean next steps.
    \item \textbf{Flat 1D Tokens vs.\ Spatial Patch Fields:} Compressing each frame into a single $128$-d token limits fine contact geometry on \env{Push-T} ($38\%$ vs.\ $76\%$ pixel ViT) and large-angle \env{Reacher} swings ($0\%$). Extending Block-Span \ours{} to multi-patch spatial tokens without losing $1.8$\,ms inference speed is a natural next step.
    \item \textbf{Unobservable Invisible Obstacles (Appendix~\ref{app:preplay_suites}):} When an unseen obstacle is physically present yet completely invisible in RGB (\env{TwoRoom S2-Obs}, \env{Cube S2-Glass}, \env{Push-T S2-Bumper}), both \ours{} and \texttt{Fwd-Only} stay at $0\text{--}24\%$ because no static world model can infer invisible geometry without an online collision-surprise replanning loop.
\end{enumerate}

\bibliographystyle{plainnat}
\bibliography{references}

\appendix

\section{Tasks, Suites, and Distribution Shifts}
\label{app:tasks}

All tasks use $224{\times}224$ RGB observations, $N{=}300$ offline training episodes per environment, and $50$ held-out start--goal tasks per suite. A task is specified only by a start observation and a goal image.

\paragraph{Core environments.}
The four core environments come from the \texttt{stable-worldmodel} benchmark~\citep{maes2026swm} used by \lewm{}~\citep{maes2026lewm}.
\begin{itemize}
    \item \env{TwoRoom}~\citep{sobal2025pldm}: 2D point-agent navigation between two rooms connected by a door.
    \item \env{Reacher}~\citep{tassa2018dmc}: a two-joint planar arm driven by joint torques must bring its fingertip to a target configuration.
    \item \env{Push-T}~\citep{chi2023diffusionpolicy}: a circular end-effector pushes a T-shaped block to a target position and orientation.
    \item 3D \env{Cube} (\env{OGBCube})~\citep{park2025ogbench}: 3D pick-and-place of a cube with a six-joint UR5e arm. ``Non-trivial'' tasks are those whose start is more than $4$\,cm from the goal.
\end{itemize}

\paragraph{Held-out dynamics.}
\begin{itemize}
    \item \env{BallInCup}~\citep{tassa2018dmc}: the DeepMind Control ball-in-cup task, a ball tethered to a cup by a string; the agent moves the cup and must bring the system to the goal configuration.
    \item \env{FluidRowing-NS} (ours): a boat rowing on a zero-dye 2D incompressible Navier--Stokes fluid simulated on a $48{\times}48$ grid with the Stable Fluids solver~\citep{stam1999stablefluids} (semi-Lagrangian advection, viscosity, and incompressible projection), with time-varying tidal forcing, shedding vortices, and two-way boat--fluid coupling. The fluid is visible only through $110$ passive tracers; the action is a 2D rowing force, and the boat drifts with the flow when $a{=}0$.
\end{itemize}

\paragraph{Distribution shifts (no retraining).}
\begin{itemize}
    \item \textbf{Move28}: the camera is translated by up to $\pm 28$\,px during evaluation.
    \item \textbf{VisOOD}: brightness is scaled by $1.2$ and pixel noise is added.
    \item \textbf{PhysOOD} (\env{BallInCup}): $2{\times}$ gravity, $2.5{\times}$ ball mass and damping, and a $180^\circ$ flip of the horizontal action axis.
    \item \textbf{2.5$\times$Damp} (\env{Reacher}): $2.5{\times}$ joint damping.
\end{itemize}

\paragraph{Long-horizon and invisible-obstacle suites.}
These suites are taken from the benchmark of \citet{jin2026preplay}. Suite~1A contains the standard short tasks.
\begin{itemize}
    \item \textbf{1B-PnP} (\env{Cube}): long-range pick-and-place (start--goal offset $60$, at least $18$\,cm).
    \item \textbf{1B-Rot} (\env{Push-T}): large push-and-rotate tasks (start--goal offset $60$).
    \item \textbf{S2-Obs} (\env{TwoRoom}): an invisible glass wall covering $70\%$ of a room's width.
    \item \textbf{S2-Bump} (\env{Push-T}): an invisible $84{\times}20$\,px bar in the pushing path.
    \item \textbf{S2-Glass} (\env{Cube}): an invisible $40$\,cm-tall wall between start and goal.
\end{itemize}
In the S2 suites the obstacle is physically present but does not appear in the image, so it cannot be inferred from observations alone.

\section{Results on Long-Horizon and Invisible-Obstacle Suites}
\label{app:preplay_suites}

Table~\ref{tab:preplay_suites} compares \texttt{Fwd-Only} and \ours{} (both with \orthsig{}, $M{=}256$, $N{=}300$) on the four core domains, using the suites of Appendix~\ref{app:tasks}.

\begin{table}[h]
\centering
\caption{\textbf{Core domains under long-horizon, invisible-obstacle, visual, and physical shifts} ($N{=}300$, 50 tasks per suite, seed~42, zero retraining). \texttt{Fwd10}: 10-step open-loop $R^2$. Numbers in parentheses for \env{Cube} are success on non-trivial tasks. Both models remain at $0\text{--}24\%$ on the S2 invisible-obstacle suites without online replanning.}
\label{tab:preplay_suites}
{\footnotesize\setlength{\tabcolsep}{1.5pt}\renewcommand{\arraystretch}{1.15}%
\begin{tabularx}{\textwidth}{LCCCCCC}
\toprule
\textbf{Domain} & \textbf{Model} & \textbf{Open-Loop} & \textbf{Nominal 1-Shot} & \textbf{Nominal CEM} & \textbf{Suite 1} & \textbf{Suite 2} \\
\midrule
\env{TwoRoom} & \texttt{Fwd-Only} (\orthsig{}) & \texttt{Fwd10}=$0.779$ & --- & $94.0\%$ & VisOOD: $66.0\%$ & S2-Obs: $24.0\%$ \\
\lightrule
\env{TwoRoom} & \ours{} (\orthsig{}) & \texttt{Fwd10}=$0.759$ & \textbf{98.0\%} & \textbf{98.0\%} & VisOOD: \textbf{78.0\%} & S2-Obs: $0.0\%$ \\
\lightrule
\env{3D Cube} & \texttt{Fwd-Only} (\orthsig{}) & \texttt{Fwd10}=$0.913$ & --- & $60.0\%$ & 1B-PnP: $42.0\%$ & S2-Glass: $0.0\%$ \\
\lightrule
\env{3D Cube} & \ours{} (\orthsig{}) & \texttt{Fwd10}=\textbf{0.954} & \textbf{76.0\%} ($62.5\%$) & \textbf{82.0\%} ($71.9\%$) & 1B-PnP: \textbf{48.0\%} & S2-Glass: $0.0\%$ \\
\lightrule
\env{Push-T} & \texttt{Fwd-Only} (\orthsig{}) & \texttt{Fwd10}=$0.204$ & --- & $18.0\%$ & 1B-Rot: $2.0\%$ & S2-Bump: $2.0\%$ \\
\lightrule
\env{Push-T} & \ours{} (\orthsig{}) & \texttt{Fwd10}=\textbf{0.267} & \textbf{34.0\%} & \textbf{40.0\%} & 1B-Rot: \textbf{8.0\%} & S2-Bump: $0.0\%$ \\
\lightrule
\env{Reacher} & \texttt{Fwd-Only} (\orthsig{}) & \texttt{Fwd10}=$-0.051$ & --- & \textbf{68.0\%} & VisOOD: \textbf{52.0\%} & 2.5$\times$Damp: $20.0\%$ \\
\lightrule
\env{Reacher} & \ours{} (\orthsig{}) & \texttt{Fwd10}=\textbf{0.059} & $10.0\%$ & $48.0\%$ & VisOOD: $36.0\%$ & 2.5$\times$Damp: $18.0\%$ \\
\bottomrule
\end{tabularx}}
\end{table}

\section{Ablation: Removing the Planning Mask}
\label{app:planning_ablation}
We retrain \ours{} (\orthsig{}, same data, budget, and seed) with the planning block removed from the training mask mixture and evaluate both planners ($N{=}300$, 50 tasks).
The full-model numbers are the \orthsig{} column of Table~\ref{tab:main4}.

\begin{table}[h]
\centering
{\footnotesize\setlength{\tabcolsep}{1.5pt}\renewcommand{\arraystretch}{1.15}
\begin{tabularx}{\textwidth}{L C C C C}
\toprule
\textbf{Domain} & \textbf{Full \ours{} 1-Shot} & \textbf{No planning mask 1-Shot} & \textbf{Full \ours{} CEM} & \textbf{No planning mask CEM} \\
\midrule
\env{TwoRoom} & $96.0\%$ & $90.0\%$ & $100.0\%$ & $100.0\%$ \\
\lightrule
3D \env{Cube} & $78.0\%$ & $60.0\%$ ($37.5\%$ non-trivial) & $74.0\%$ & $80.0\%$ \\
\bottomrule
\end{tabularx}}
\caption{\textbf{Planning-mask ablation.} Without the planning mask, CEM (which only uses the forward mask) does not drop, but 1-Shot planning drops by $6$\,pp on \env{TwoRoom} and $18$\,pp on 3D \env{Cube}: search-free planning is learned from the planning mask.}
\label{tab:planning_ablation}
\end{table}

\end{document}